\documentclass[letterpaper]{article}
\usepackage{aaai2027}
\usepackage[hyphens]{url}
\usepackage{graphicx}
\usepackage{natbib}
\usepackage{caption}
\usepackage{algorithm}
\usepackage{algorithmic}
\usepackage[table]{xcolor}
\usepackage{newfloat}
\usepackage{listings}
\DeclareCaptionStyle{ruled}{labelfont=normalfont,labelsep=colon,strut=off}
\floatstyle{ruled}
\newfloat{listing}{tb}{lst}{}
\floatname{listing}{Listing}

\usepackage{booktabs}
\usepackage{amsmath}
\usepackage{amssymb}
\usepackage{multirow}
\usepackage{tikz}
\usetikzlibrary{positioning,calc,arrows.meta,decorations.pathreplacing}
\definecolor{Salmon}{RGB}{250,128,114}
\definecolor{PineGreen}{RGB}{1,121,111}
\definecolor{MidnightBlue}{RGB}{25,25,112}

\nocopyright

\title{Beyond Synthetic Priors: \\ Context-Aware Learning Curve Extrapolation for Data Collection}
\author{
    Cheng Yan\textsuperscript{\rm 1},
    Steven Adriaensen\textsuperscript{\rm 2},
    Johannes Hog\textsuperscript{\rm 2},
    Herilalaina Rakotoarison\textsuperscript{\rm 3},
    Tom Viering\textsuperscript{\rm 1}
}
\affiliations{
    \textsuperscript{\rm 1}Delft University of Technology,
    \textsuperscript{\rm 2}University of Freiburg,
    \textsuperscript{\rm 3}University of Helsinki
}

\begin{document}

\maketitle

\begin{abstract}

Learning curves describe how a machine learning algorithm's performance changes with more training data.
In applications where data collection or annotation is costly, learning curves can be extrapolated to estimate future data requirements and reduce labeling waste.
However, extrapolation remains challenging when curve shapes vary substantially across learners and tasks.
Existing Bayesian curve extrapolators rely on hand-designed synthetic priors, which are difficult to specify manually for such heterogeneous curve distributions.
Instead, we train a state-of-the-art transformer architecture directly on real learning curve data.
We design a curve augmentation scheme and combine it with a content-free register token, yielding Real-LC-PFN, a generic learning curve extrapolator.
Building on it, we investigate which readily available contextual information improves extrapolation.
We find that conditioning on learner identity and observed training performance helps, whereas dataset meta-features do not.
This leads to CTX-LC-PFN, a context-aware extrapolator.
We instantiate and evaluate our approach on LCDB 1.1, the largest benchmark of sample-wise learning curves for tabular classification, where our methods improve extrapolation accuracy and uncertainty calibration.
Furthermore, we evaluate our extrapolators on a sequential data-collection task called Learn-Optimize-Collect (LOC).
We significantly improve over parametric baselines, such as power laws, wasting less labeling budget, reaching the target performance more often, and reducing decision time by up to two orders of magnitude.

\end{abstract}

\begin{links}
    \link{Code}{https://github.com/learning-curve-research/CTX-LC-PFN}
\end{links}

\section{Introduction}
Learning curves are a fundamental concept in machine learning, characterizing how an algorithm’s performance evolves as a function of experience. In this context, it is important to distinguish between two common notions of experience. Epoch-wise learning curves, also referred to as training curves, measure performance or optimization loss as a function of training iterations or epochs. In contrast, sample-wise learning curves describe the relationship between a model's performance and the training set size. These curves (hereafter referred to as \emph{learning curves}) serve as a practical tool for data-centric decision making \citep{viering2022shape, mohr2024learning}.
For example, learning curves can be used to estimate how much data is required to reach a target performance~\citep{mahmood2022much,mahmood2025optimizing}. Underestimating this requirement misses the target, which can lead to business costs. Overestimating it wastes labeling budget. Therefore, the more accurate and calibrated the learning curve extrapolation, the smaller the financial burden.

Modeling learning curves, especially extrapolating performance from smaller training datasets to larger ones, is often approached via parametric modeling (e.g., power laws or exponentials) \citep{gu2001modelling, kaplan2020scaling, mohr2022lcdb}.
\citet{domhan2015speeding} extrapolate epoch-wise learning curves with a Bayesian method, but its inference is computationally expensive.
Recently, \citet{adriaensen2023efficient} proposed Learning Curve Prior-Data Fitted Networks (LC-PFN), demonstrating that such computations can be significantly sped up by training a transformer to amortize the Bayesian computation using in-context learning \citep{brown2020language, muller2022transformers}. This results in state-of-the-art performance for epoch-wise curves, showing the suitability of the LC-PFN architecture for this task.

However, hand-designing a suitable prior is difficult when learning curves vary substantially across learners and tasks, as is particularly common in tabular classification \citep{viering2022shape, yan2025lcdb}. This is an important setting because tabular data is widespread in science and industry, while labels often require costly expert annotation~\citep{borisov2022deep, vanbreugel2024position}. We therefore replace the hand-designed prior with one learned from a database of previously observed curves. This motivates our research question:

\begin{quote}
    \emph{How can LC-PFN be effectively trained on real learning curves, and which auxiliary context can make its extrapolations more trustworthy?}
\end{quote}

\begin{figure*}[t]
    \centering
    \includegraphics[width=\linewidth]{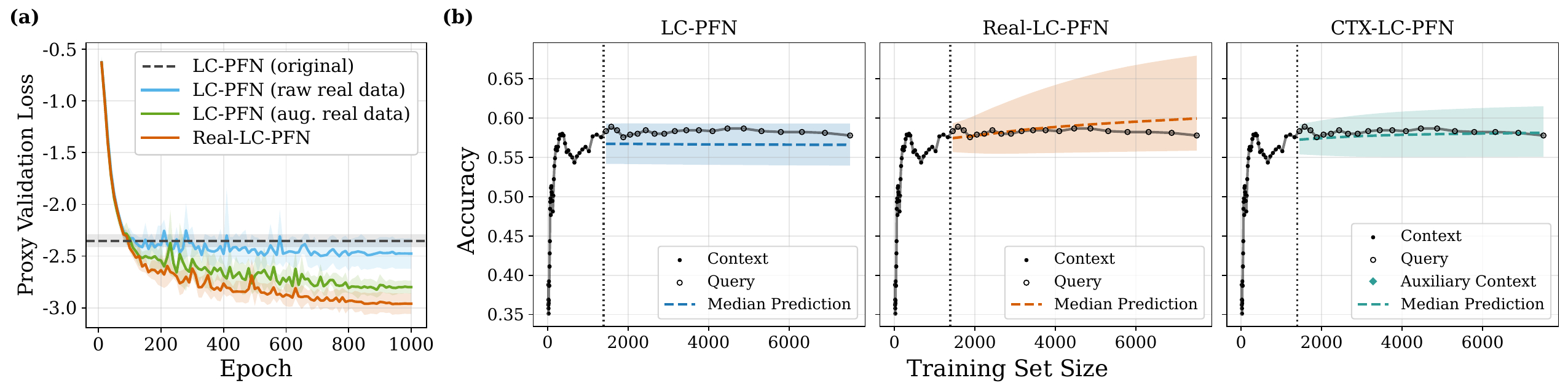}
    \caption{
    (a) Augmentation on real data and a single content-free register token improve validation NLL.
    The resulting generic extrapolator, Real-LC-PFN, uses only the observed curve prefix and query training set sizes. Lines show means over five random splits and shading the standard deviation.
    (b) Learning curve extrapolation as in-context inference. The observed portion up to the cutoff serves as context, where both training set sizes and generalization performance are known; beyond it, the model receives only the query training set sizes and predicts a distribution over accuracies. Of our two models, conditioning on auxiliary context lets CTX-LC-PFN often predict more accurately with higher confidence than Real-LC-PFN. }
    \label{fig:real-lc-pfn}
    \label{fig:inference-example}
\end{figure*}

To answer this, we design a curve augmentation scheme and add a single content-free register token~\citep{darcetvision} to LC-PFN. The augmentation combines a monotone warp of the curve values with an amplitude squeeze. Together, these yield Real-LC-PFN, a generic learning curve extrapolator trained on real data that uses only the observed curve prefix and query training set sizes (Figure~\ref{fig:real-lc-pfn}a).

Building on this baseline, we next consider uncertainty. A broad empirical prior over heterogeneous datasets and learners appropriately yields high uncertainty when extrapolating from a partial curve alone.
To reduce this uncertainty, we investigate which readily available context helps extrapolation, covering learner identity, training performance, and dataset meta-features. Extensive experiments with dataset meta-features find no improvement in predictive likelihood. This understanding leads to CTX-LC-PFN, a Context-Aware Learning Curve Prior-Data Fitted Network that conditions its predictive distribution on learner identity and training performance (Figure~\ref{fig:inference-example}b).
On the largest learning curve benchmark, LCDB 1.1 \citep{yan2025lcdb}, CTX-LC-PFN improves both extrapolation accuracy and uncertainty calibration across different cutoffs.

Beyond extrapolation, we ask whether the learned predictive distributions can support cost-aware data collection.
The goal is to reach a target performance while balancing the cost of collecting additional samples against the penalty for failure.
\citet{mahmood2025optimizing} proposed Learn-Optimize-Collect (LOC), a sequential decision-making framework that plans data collection rounds by estimating the distribution of the required training set size from bootstrapped parametric fits.
We replace this bootstrap procedure with a single forward pass that produces the distribution in closed form.
Across the evaluated settings, our method nearly always reaches the target, collects less excess data, and reduces decision time by up to two orders of magnitude.

\noindent Our contributions are:
\begin{itemize}
    \item We design a curve augmentation scheme and combine it with a content-free register token to obtain Real-LC-PFN, a generic extrapolator trained on real learning curves that needs no hand-designed synthetic prior.

    \item We investigate which auxiliary context is useful for learning curve extrapolation, and propose CTX-LC-PFN, which uses learner identity and training performance to improve its accuracy and uncertainty calibration.

    \item We show that PFN predictive distributions can be embedded in the Learn-Optimize-Collect (LOC) cost-aware data collection framework, yielding lower failure rates, lower over-collection cost, and substantially faster decisions than parametric surrogates.
\end{itemize}

\section{Preliminaries \& Related Work}

\paragraph{Learning Curve Modeling.} Sample-wise learning curves characterize the relationship between training set size and model performance. A common approach is to fit parametric functions, such as power laws or exponentials, to support performance prediction \citep{gu2001modelling, figueroa2012predicting}. Most prominently, scaling laws provide a robust parametric framework for vision and language data \citep{kaplan2020scaling, hoffmann2022training, alabdulmohsin2022revisiting}.
However, sample-wise learning curves can be non-monotone, with more data sometimes yielding worse performance, and can exhibit highly diverse shapes \citep{viering2022shape}. This challenge is particularly visible in the largest tabular learning curve benchmark, LCDB 1.1~\citep{yan2025lcdb}, where parametric models often struggle \citep{yan2025lcdb, cazacutransformers}.
Indeed, they often fail to outperform the simple but strong heuristic of last-value extrapolation \citep{mohr2022lcdb, kielhofer2024learning}.

In light of these limitations, Bayesian approaches~\citep{klein2017learning,klein2017fast,garnelo2018conditional,garnelo2018neural,gordon2020convolutional,muller2022transformers} offer more flexible, data-driven extrapolation. Inspired by Prior-Data Fitted Networks (PFNs)~\citep{muller2022transformers}, LC-PFN~\citep{adriaensen2023efficient} pretrains a transformer on synthetic curves sampled from the hand-designed prior of \citet{domhan2015speeding}, which combines several parametric curve families. Given an observed curve prefix, it predicts distributions at larger training set sizes in a single forward pass. Related work has applied PFNs to scaling curves~\citep{lee2025bayesian}, continued pretraining tabular PFNs on real datasets~\citep{garg2025real,grinsztajn2025tabpfn}, and trained PFN-style extrapolators on real epoch-wise curves for freeze-thaw HPO~\citep{lee2025cost,athanasiadis2025tune}. We focus on sample-wise learning curves, combine data augmentation with a register token for direct training on real curves, and investigate which auxiliary context improves the predictive distribution.

Conditioning PFNs on prior information about the optimum has previously been explored in black-box Bayesian optimization~\citep{muller2023pfns4bo,rakotoarison2026alpha} and in freeze-thaw hyperparameter optimization~\citep{rakotoarison2024context}.
Outside the PFN framework, auxiliary-context conditioning has also been explored for learning curve extrapolation and forecasting, including conditioning on hyperparameter configurations \citep{klein2017learning, jawed2021multi}, dataset meta-features~\citep{jawed2021multi}, multiple observed curves \citep{ruhkopf2023masif}, the curves of related tasks (e.g., language pairs or model sizes) via a multi-output Gaussian process~\citep{schram2025zeroshot}, neural architecture descriptors~\citep{ding2025architecture}, and task difficulty estimates~\citep{li2026difficulty}.
These approaches differ from ours either in setting (e.g., epoch-wise curves) or in paradigm (single-task training rather than in-context inference).

\paragraph{Content-Free Register Tokens.}
Auxiliary memory tokens provide transformers with additional computational capacity \citep{burtsev2020memory,bulatov2022recurrent}.
Register tokens serve a related but content-free role: they absorb computation otherwise assigned to low-information image patches \citep{darcetvision}.
Attention sinks in language models reveal a related phenomenon, where semantically uninformative positions attract disproportionate attention \citep{xiaoefficient}.
Among PFNs, TabPFN-3 uses learned content-free tokens to summarize all features of a data point as a fixed-size vector~\citep{grinsztajn2026tabpfn}.
TabSwift likewise adds learnable register tokens to provide global context and stabilize pretraining~\citep{liu2026tabswift}.
Our register token acts as an attention sink (see Appendix).

\paragraph{Performance Prediction and Data Collection.} Learning curve extrapolation can help both performance prediction and data collection planning across domains, including tabular data \citep{figueroa2012predicting}, language \citep{kolachina2012prediction, alabdulmohsin2022revisiting}, and computer vision \citep{mahmood2022much, jain2023meta}.
Most extrapolators are evaluated in performance space (e.g., MAE of accuracy), yet the same error can have different consequences at different training set sizes.
Accordingly, \citet{mahmood2022optimizing, mahmood2025optimizing} formulate data collection as a cost-aware sequential decision problem and introduce the Learn-Optimize-Collect (LOC) framework.
We integrate our PFN extrapolators into the LOC framework to guide collection decisions, reducing target failures and excess data collection while substantially shortening decision time.

\section{Problem Formulation}
\label{sec:problem-formulation}
We consider two related problems: learning curve extrapolation and cost-aware data collection.

\subsection{Learning Curve Extrapolation}
We formulate sample-wise learning curve extrapolation generally and instantiate it on tabular classification tasks. Let \(D\) denote a dataset of labeled examples, and let \(L\) denote a learner (e.g., a decision tree). Each dataset--learner pair \((D,L)\) is associated with multiple individual learning curves obtained from repeated data splits. For an individual curve, we use \(x_{1:N}=(x_1,\ldots,x_N)\) to denote the increasing sequence of evaluated training set sizes, where \(x_i\) is called an anchor, \(N\) is the number of anchors, and \(x_N\) is the largest training set size.
The number of anchors \(N\) varies across pairs \((D,L)\), since datasets differ in size and some learners cannot be trained at certain training set sizes.
We use \(y_{1:N}=(y_1,\ldots,y_N)\) to denote the corresponding generalization performances.
Together, these observations form the complete individual learning curve \(\mathbf{C}_{1:N}=\{(x_i,y_i)\}_{i=1}^{N}\).
For the extrapolation task, given a cutoff \(1<n<N\), we observe only the partial curve \(\hat{\mathbf{C}}_{1:n}=\{(x_i,y_i)\}_{i=1}^{n}\) and aim to predict the future performance values \(y_{n+1:N}\) at larger training set sizes \(x_{n+1:N}\); we report the observed portion as \(x_n/x_N\).
For \(i=1,\ldots,n\), we call \(x_i\) and \(y_i\) the train sizes and targets, while for \(i=n+1,\ldots,N\), we call them the query sizes and targets.

The observed curve prefix does not necessarily determine a unique extrapolation. Similar prefixes can be produced by different learners or datasets, yet diverge at larger training set sizes. To reduce this ambiguity, we consider auxiliary contextual information. The learner identity \(L\) specifies which algorithm generated the curve. In addition to the generalization performance \(y_i\), we denote by \(y_i^{\mathrm{tr}}\) the performance of \(L\) on the training examples used to fit it; the sequence \(y_{1:N}^{\mathrm{tr}}=(y_1^{\mathrm{tr}},\ldots,y_N^{\mathrm{tr}})\) forms the training performance curve.

\begin{algorithm}[t]
    \caption{Learn-Optimize-Collect (LOC) Framework}
    \label{alg:pfn-loc}
    \small
    \raggedright
    \begin{algorithmic}[1]
    \STATE \textbf{Input:} training set sizes (anchors) \(x_{1:N}\), observed prefix \(\hat{\mathbf C}_{1:n_0}\), data requirement surrogate \(\mathcal S\), target performance \(V^\star\), max rounds \(T\), per-sample cost \(c\), penalty \(P\)

    \STATE \(t\leftarrow1\),\ \ \(\mathit{Cost}\leftarrow0\),\ \ \(V\leftarrow\max_{i\le n_0}y_i\)
    \WHILE{\(V<V^\star\) \textbf{and} \(t\le T\) \textbf{and} \(n_{t-1}<N\)}

        \STATE \textbf{Learn:} estimate the data requirement CDF \(\hat F(x)=\Pr(x^\star\le x\mid\hat{\mathbf C}_{1:n_{t-1}})\) with the surrogate \(\mathcal S\)

        \STATE \textbf{Optimize:} minimize the expected-cost objective~\eqref{eq:loc-costtogo} with \(\hat F\) by projected gradient descent over the remaining rounds' sizes; round up to the next anchor \(x_{n_t}\)

        \STATE \textbf{Collect:} acquire additional samples until reaching \(x_{n_t}\), train at the new anchors, and extend the prefix to \(\hat{\mathbf C}_{1:n_t}\)

        \STATE \(\mathit{Cost}\leftarrow \mathit{Cost}+c(x_{n_t}-x_{n_{t-1}})\); \(V\leftarrow\max_{i\le n_t}y_i\); \(t\leftarrow t+1\)

    \ENDWHILE
    \STATE \textbf{if} \(V<V^\star\) \textbf{then} \(\mathit{Cost}\leftarrow \mathit{Cost}+P\)
    \STATE \textbf{Output:} final collected size \(x_{n_{t-1}}\), total cost \(\mathit{Cost}\), final performance \(V\)
    \end{algorithmic}
\end{algorithm}

\subsection{Cost-Aware Data Collection}

\citet{mahmood2025optimizing} introduced the Learn-Optimize-Collect (LOC) framework, which models data collection as a sequential decision problem.
The problem starts with some initially collected data \(x_{n_0}\) and the corresponding partial learning curve \(\hat{\mathbf C}_{1:n_0}\), the so-called observed portion.
Then there are \(T\) rounds; in each round, we decide how much more data to collect.
After collecting, we observe the extended partial curve corresponding to our data collection decision.
The goal is to reach a target performance \(V^\star\) at minimal total cost: missing the target after round \(T\) incurs a large penalty \(P\), while each collected sample costs \(c\), so we should not over-collect either.

To solve this problem, LOC repeats a Learn-Optimize-Collect loop, summarized in Algorithm~\ref{alg:pfn-loc}.
In the Learn step, LOC estimates the data requirement \(x^\star\), the smallest training set size at which the curve reaches \(V^\star\), with a surrogate \(\mathcal S\).
Specifically, \(\mathcal S\) fits a power-law function to bootstrap resamples of the observed curve \(\hat{\mathbf C}_{1:n}\), where \(n\) is the current cutoff, yielding requirement estimates that form the Cumulative Distribution Function (CDF) \(\hat F(x)=\Pr(x^\star\le x\mid\hat{\mathbf C}_{1:n})\).
A Kernel Density Estimator (KDE) smooths this CDF to make it differentiable.
Given \(\hat F\), the Optimize step plans all \(T\) rounds.
Let \(n_t\) denote the cutoff after round \(t\), so that \(n_0\) is the initial cutoff and \(n_1\le\cdots\le n_T\) are the decision variables. LOC minimizes the expected-cost objective function:
\begin{equation}
\sum_{t=1}^{T} c\,(x_{n_t}-x_{n_{t-1}})\,\bigl(1-\hat F(x_{n_{t-1}})\bigr)
\;+\; P\,\bigl(1-\hat F(x_{n_T})\bigr).
\label{eq:loc-costtogo}
\end{equation}
Round \(t\) incurs its acquisition cost \(c\,(x_{n_t}-x_{n_{t-1}})\) only if the data collected so far is insufficient, which happens with probability \(1-\hat F(x_{n_{t-1}})\).
The penalty \(P\) is incurred if the target is still missed after the last round.
LOC relaxes the collection sizes to continuous values, minimizes~\eqref{eq:loc-costtogo} by projected gradient descent, and rounds the executed size up to the next anchor.
Following model predictive control, the Collect step executes only the current round's decision, after which \(\hat F\) is re-estimated on the extended curve.
The loop ends when \(V^\star\) is reached or the \(T\) rounds are exhausted.

\section{Methods}
We propose two extrapolators, Real-LC-PFN and CTX-LC-PFN, and a PFN-based LOC for the data collection task.

\subsection{Real-LC-PFN}
\label{sec:real-lc-pfn}
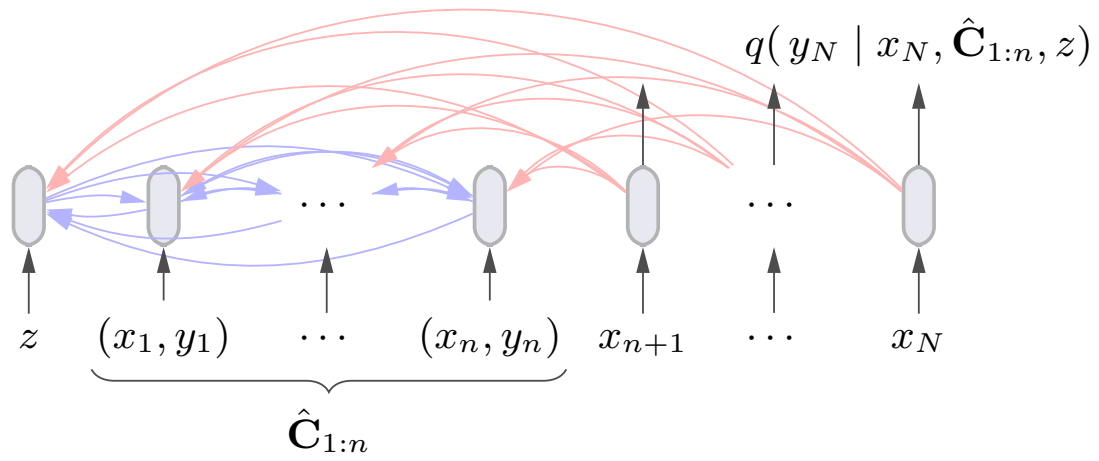
\begin{figure}[t]
    \centering
    \resizebox{0.95\linewidth}{!}{%
    \newcommand{\lastidx}{n+1}
    \newcommand{\evalidx}{n+1}
    \newcommand{\setofpairs}[2]{\{(x_1^{#1}, y_1^{#1}),\dots,(x_{#2}^{#1}, y_{#2}^{#1})\}}
    \newcommand{\seq}[1]{$\setofpairs{#1}{\lastidx{}}$}
    \newcommand{\xypair}[1]{$(x_{#1},y_{#1})$}
    \newcommand{\qattbend}{40}
    \def\innerdistance{2.2em}
    \def\outdistane{1.8em}
    \def\indistane{2.2em}

    \begin{tikzpicture}[remember picture,
      inner/.style={circle,draw=blue!50,fill=blue!20,thick,inner sep=3pt},
    ]
    \tikzstyle{bigbox} = [thick, fill=white, rounded corners, rectangle,draw=black!30]
    \tikzstyle{sample} = [thick, minimum size=0.6cm, rounded corners,rectangle, fill=Salmon!10,draw=black!30]
    \tikzstyle{loss} = [thick, minimum size=0.6cm, rounded corners,rectangle, fill=PineGreen!10,draw=black!30]
    \tikzstyle{timestep} = [thick,minimum width=0.2cm,minimum height=.6cm, rounded corners,rectangle, fill=MidnightBlue!10,draw=black!30]
    \tikzstyle{querytimestep} = [thick,minimum width=0.2cm,minimum height=.6cm, rounded corners,rectangle, fill=MidnightBlue!10,draw=black!30]
    \tikzstyle{innerattention} = [draw=blue!30,-{Triangle[length=2mm, width=1mm]},]
    \tikzstyle{queryattention} = [draw=red!30,-{Triangle[length=2mm, width=1mm]},]
    \tikzstyle{output} = [draw=black!70,-{Triangle[length=2mm, width=1mm]},]
    \tikzstyle{input} = [draw=black!70,-{Triangle[length=2mm, width=1mm]},]
    \tikzstyle{every node} = [font=\footnotesize,]

    \node[timestep] (z0) {};
    \node[timestep, right=\innerdistance of z0] (t1) {};
    \node[timestep, draw=none, fill=none, right=\innerdistance of t1] (t2) {$\cdots$};
    \node[timestep, right=\innerdistance of t2] (t3) {};

    \draw [ innerattention] (t1) to [bend left=15] (t2);
    \draw [ innerattention] (t1) to [bend left=30] (t3);
    \draw [ innerattention] (t2) to [bend right=15] (t1);
    \draw [ innerattention] (t2) to [bend left=15] (t3);
    \draw [ innerattention] (t3) to [bend right=30] (t1);
    \draw [ innerattention] (t3) to [bend right=15] (t2);

    \draw [ innerattention] (z0) to [bend left=12] (t1);
    \draw [ innerattention] (t1) to [bend left=12] (z0);
    \draw [ innerattention] (z0) to [bend left=18] (t2);
    \draw [ innerattention] (t2) to [bend left=18] (z0);
    \draw [ innerattention] (z0) to [bend left=24] (t3);
    \draw [ innerattention] (t3) to [bend left=24] (z0);

    \coordinate (inputbase) at ($(z0.south)+(0,-\indistane)$);
    \node[anchor=base] (iz) at (z0|-inputbase) {$z$};

    \node[anchor=base] (i1) at (t1|-inputbase) {$(x_1,y_1)$};
    \node[anchor=base] (i2) at (t2|-inputbase) {$\cdots$};
    \node[anchor=base] (i3) at (t3|-inputbase) {$(x_n,y_n)$};

    \draw [draw=black!70,
        decorate,
        decoration = {brace, mirror,
            raise=.7em,
            amplitude=5pt}] ([xshift=.25em]i1.west) --  ([xshift=-.25em]i3.east)
        node[pos=0.5,below=1.2em,black]{$\hat{\mathbf C}_{1:n}$};

    \node[querytimestep, right=2.6em of t3] (q1) {};
    \node[querytimestep, draw=none, fill=none, right=1.5em of q1] (q2) {$\cdots$};
    \node[querytimestep, right=1.8em of q2] (q3) {};

    \draw [ queryattention] (q1) to [bend right=38] (z0);
    \draw [ queryattention] (q1) to [bend right=40] (t1);
    \draw [ queryattention] (q1) to [bend right=40] (t2);
    \draw [ queryattention] (q1) to [bend right=40] (t3);

    \draw [ queryattention] (q2) to [bend right=45] (z0);
    \draw [ queryattention] (q2) to [bend right=40] (t1);
    \draw [ queryattention] (q2) to [bend right=40] (t2);
    \draw [ queryattention] (q2) to [bend right=40] (t3);

    \draw [ queryattention] (q3) to [bend right=45] (z0);
    \draw [ queryattention] (q3) to [bend right=40] (t1);
    \draw [ queryattention] (q3) to [bend right=40] (t2);
    \draw [ queryattention] (q3) to [bend right=40] (t3);

    \coordinate[above=\outdistane of q1] (d0);
    \coordinate[above=\outdistane of q2] (d1);
    \node[above=\outdistane of q3] (d2) {$q(\,y_N\mid x_N, \hat{\mathbf C}_{1:n}, z)$};
    \draw [ output] (q1) -- (d0);
    \draw [ output] (q2) -- (d1);
    \draw [ output] (q3) -- (d2);

    \node[anchor=base] at (q1|-inputbase) (i4) {$x_{n+1}$};
    \node[anchor=base] at (q2|-inputbase) (i5) {$\cdots$};
    \node[anchor=base] at (q3|-inputbase) (i6) {$x_N$};

    \draw [ input] (iz.north) -- (z0.south);
    \draw [ input] (i1.north) -- (t1.south);
    \draw [ input] (i2.north) -- (t2.south);
    \draw [ input] (i3.north) -- (t3.south);
    \draw [ input] (i4.north) -- (q1.south);
    \draw [ input] (i5.north) -- (q2.south);
    \draw [ input] (i6.north) -- (q3.south);
    \end{tikzpicture}%
    }
    \caption{Overview of our models' architectures. For Real-LC-PFN, $z$ is a learned content-free register token shared across all curves. For CTX-LC-PFN, one or more tokens $z$ are added as auxiliary context inputs. The PFNs then predict generalization performance at larger training set sizes in one forward pass. Blue arrows denote attention within the context tokens $z$ and the observed prefix $\hat{\mathbf C}_{1:n}$, while red arrows denote predictions at future query inputs reading this set independently, with no query--query attention; upward arrows are prediction heads.}
    \label{fig: architecture}
\end{figure}

Real-LC-PFN is a variant of LC-PFN~\citep{adriaensen2023efficient} trained on real learning curves with designed data augmentation and a content-free register token that serves as an attention sink.
Prior work introduced LC-PFN~\citep{adriaensen2023efficient}, a transformer-based probabilistic model trained on synthetic learning curves. For each training batch, it samples a cutoff \(n\) at random. For every curve in the batch, the observed prefix \(\hat{\mathbf{C}}_{1:n}\) serves as the context, while the remaining training set sizes \(x_{n+1:N}=(x_{n+1},\ldots,x_N)\) serve as query inputs. At each query size \(x_i\), the model parameterizes
\( q_\theta(y_i\mid\hat{\mathbf{C}}_{1:n},x_i). \)
The model is trained by minimizing the Negative Log-Likelihood (NLL) over all query targets:
\( \mathcal{L}(\theta) = -\sum_{i=n+1}^{N} \log q_\theta(y_i\mid\hat{\mathbf{C}}_{1:n},x_i). \)
Concretely, each observed pair \((x_i,y_i)\) and each query size is embedded as an input token of a transformer encoder, whose prediction head outputs a binned distribution over the corresponding target \(y_i\); the attention pattern is shown in Figure~\ref{fig: architecture}.

To improve generalization, we augment each curve with a two-stage transformation during training. In the first stage, we reshape the curve by mapping each performance value $y$ to $\tilde{y} = F_{\mathrm{Beta}}(y; \mu, \kappa)$, where \(F_{\mathrm{Beta}}\) is the cumulative distribution function of a Beta distribution with mode \(\mu\) and concentration \(\kappa\). This transformation rescales the curve’s performance range while preserving the order of its values.
In the second stage, applied with probability \(q\), we shrink the transformed
values toward a common point \(\gamma\) by setting \(g(y) = \gamma + s(\tilde{y} - \gamma)\) with \(s\in(0,1]\); Figure~\ref{fig:real-lc-pfn}a shows how augmentation and the register token each improve the proxy validation NLL. See Appendix for more details.

On the architecture side, we add a single content-free register token that acts as an attention sink. For Real-LC-PFN, \(z\) in Figure~\ref{fig: architecture} is this register token, a randomly initialized vector shared across all curves. During training, the model learns how much attention to place on it. Notably, a register frozen at all zeros performs similarly to the learned one, suggesting that the benefit comes from the extra attention slot rather than from the token's learned content (see Appendix).

\subsection{CTX-LC-PFN}
To further reduce the extrapolation ambiguity of similar prefixes in Figure \ref{fig:inference-example}b, CTX-LC-PFN uses the same architecture but replaces the content-free token with informative auxiliary context.
It conditions the predictive distribution at each future query input on compact context tokens \(z\), \( q_\theta(y_i\mid \hat{\mathbf{C}}_{1:n},x_i,z), \) as illustrated in Figure~\ref{fig: architecture}.
Specifically, we instantiate \(z\) with a learner identity token (\(z_L\)) and a training performance token (\(z_T\)).
The learner token \(z_L\) is a learnable embedding that identifies which algorithm \(L\) generated the curve. This can be informative because curve shapes are often strongly learner-dependent~\citep{yan2025lcdb}.
The training performance token \(z_T\) is the last observed training performance \(y_n^{\mathrm{tr}}\), offering a signal of task difficulty relative to the learner's capacity.

We also considered dataset meta-features~\citep{feurer2015metafeature}, i.e.\ summary statistics of a dataset such as its number of features, as a context source, but none of them improves the mean predictive likelihood (Section~\ref{sec:which-context}), so CTX-LC-PFN does not use them.
Interestingly, richer context is not always better. Conditioning on all auto-sklearn meta-features, or on the full observed training performance curve, degrades extrapolation because the model overfits to the overly specific context (see Appendix).

\subsection{PFN-based LOC}

Our PFN-based method adjusts exactly one component of Algorithm~\ref{alg:pfn-loc}, the requirement surrogate \(\mathcal S\) in the Learn step. The Optimize and Collect steps remain the same as in \citet{mahmood2025optimizing}.
Specifically, instead of bootstrapping parametric fits, we query a trained PFN via a forward pass on the current observed portion \(\hat{\mathbf C}_{1:n}\) and the future training set sizes.
The predictive distribution \(q_\theta\) at each future training set size yields the per-anchor probability of reaching the target, \(p_i=\Pr_{q_\theta}(y_i\ge V^\star)\).
The requirement satisfies \(x^\star\le x_j\) exactly when at least one anchor up to \(x_j\) reaches the target.

When the future target performances are non-negatively dependent given the observed partial curve and context, the data requirement CDF \(F(x_j)=\Pr\bigl(x^\star\le x_j\mid\hat{\mathbf C}_{1:n}\bigr)\) is bounded by
\begin{equation}
\max_{n<i\le j} p_i\;\le\;F(x_j)\;\le\;1-\prod_{i=n+1}^{j}\bigl(1-p_i\bigr).
\label{eq:pfn-cdf}
\end{equation}
The left inequality always holds, since reaching the target at any anchor up to \(x_j\) is sufficient. For monotone curves, reaching the target at any earlier point implies reaching it at \(x_j\), making the lower bound an equality.
The optimistic upper bound is the closed form under conditional independence, where every future point must miss the target independently. Since real learning curves are not always monotone, we use the upper bound as the estimate \(\hat F\); the Appendix compares it with the lower bound and with an autoregressive estimate.
\(\hat F\) is a closed-form function of the point marginals, and linear interpolation between anchors makes it differentiable for projected gradient descent.
The Appendix provides more details, including a PFN surrogate variant that uses KDE smoothing.

\section{Learning Curve Extrapolation}
\label{sec:lc-extrapolation}

\subsection{Experimental Setup}
We evaluate mainly on LCDB 1.1 Clean, a curated subset of LCDB 1.1~\citep{yan2025lcdb}. For each learner--dataset pair, LCDB 1.1 provides training and generalization performance curves under multiple random splits of the underlying tabular dataset.
For training PFNs, we split LCDB~1.1 Clean at the dataset level into 80/10/10 training, validation, and test datasets over five random seeds; the validation datasets are used for early stopping.
The Appendix details the benchmark.

\begin{figure*}[t]
    \centering
    \includegraphics[width=1.0\textwidth]{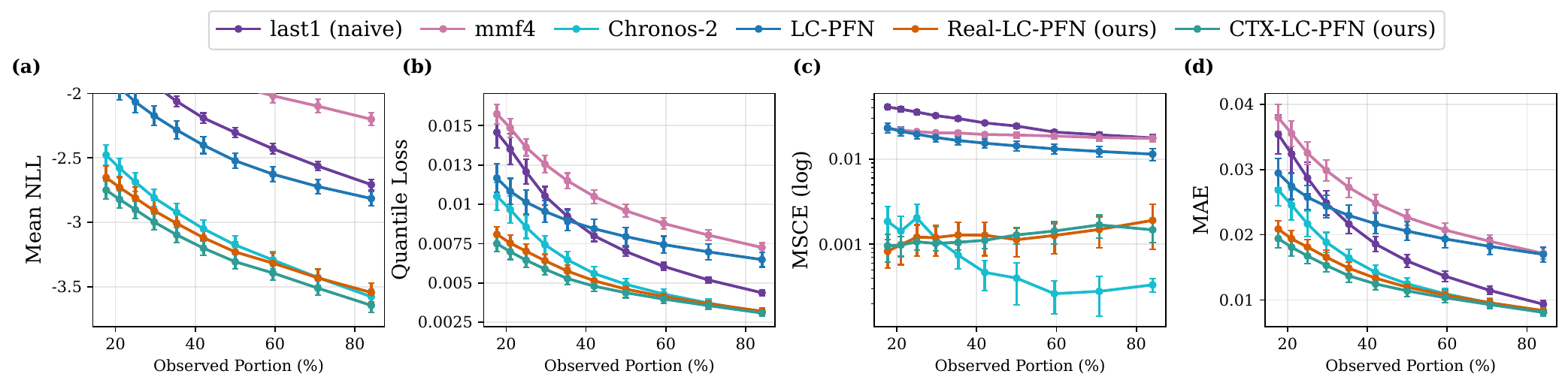}
    \caption{Our CTX-LC-PFN leads on likelihood and calibration. Benchmarking predictive uncertainty and performance prediction. Metric details are given in the Appendix. Error bars indicate the standard error over five random splits of the data.
    (a) Negative log-likelihood (NLL, $\downarrow$).
    (b) Quantile loss \citep{koenker2001quantile} (or pinball loss, $\downarrow$).
    (c) Mean squared calibration error (MSCE;~\citealp{kuleshov2018accurate}, $\downarrow$).
    (d) Mean absolute error (MAE, $\downarrow$).}
    \label{fig: benchmark metric summary}
\end{figure*}

\begin{figure}[!t]
    \centering
    \includegraphics[width=0.8\linewidth]{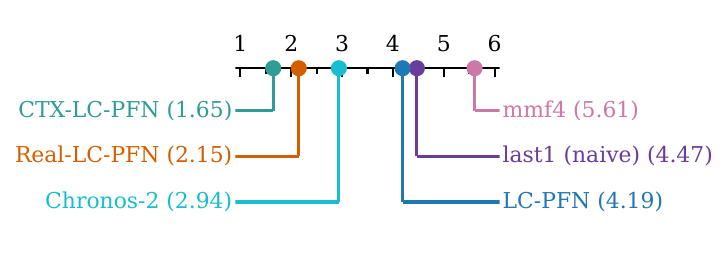}
    \caption{Critical diagram of NLL ranks over test curves (lower is better). Each held-out curve's NLL is first averaged over all query points and cutoffs, and then serves as one sample for the paired Wilcoxon signed-rank tests with Holm correction ($\alpha=0.05$). }
    \label{fig:nll-cd-aggregate}
\end{figure}

\begin{figure}[!t]
    \centering
    \includegraphics[width=0.68\linewidth]{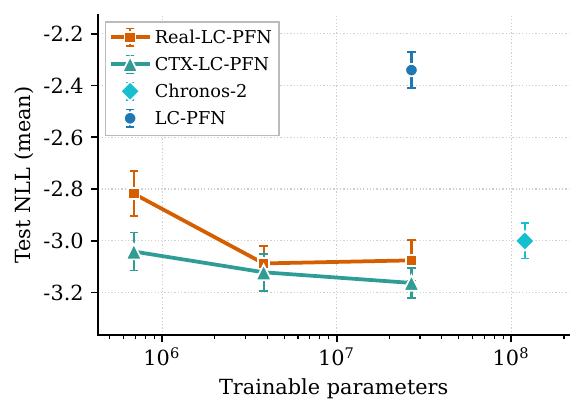}
    \caption{CTX-LC-PFN improves consistently with model size, and context helps most at the smallest model. Test NLL ($\downarrow$, mean over the ten observed portions) against trainable parameters for Real-LC-PFN and CTX-LC-PFN at three model sizes, and for the original LC-PFN and Chronos-2. Error bars indicate the standard error over five random splits of the data.}
    \label{fig:scaling-test}
\end{figure}

We train PFNs at three backbone sizes from the architecture grid of LC-PFN: small (0.69M parameters), medium (3.81M) and large (26.79M, the size of the released LC-PFN checkpoint).
In the extrapolation benchmark (Figures~\ref{fig: benchmark metric summary} and~\ref{fig:nll-cd-aggregate}), Real-LC-PFN and CTX-LC-PFN use the large backbone, as does the learner-token analysis with $z_L$ as the only context token. The dataset meta-feature analysis uses the medium backbone.
Figure~\ref{fig:scaling-test} scales the backbone over these three sizes, and the Appendix scales the training data.

As baselines, we evaluate the common parametric models \textit{exp4}, \textit{pow4}, and \textit{mmf4}; the best-performing \textit{mmf4}, defined as $y=\frac{ab + c x^d}{b + x^d}$, serves as the representative parametric baseline. We also include \textit{last1}, which predicts all future values by the last observed one. For probabilistic prediction, each baseline's point prediction serves as the mean of a Gaussian whose scale is estimated per cutoff and horizon from training set residuals; discretizing this Gaussian into the same frequency-based bins as the PFN models yields the predictive distribution (see Appendix).
For the original pretrained LC-PFN, we use the released best-performing variant.
Finally, we include Chronos-2~\citep{ansari2025chronos2}, a state-of-the-art pretrained time-series forecaster.

\begin{figure}[t]
    \centering
    \includegraphics[width=1.0\linewidth]{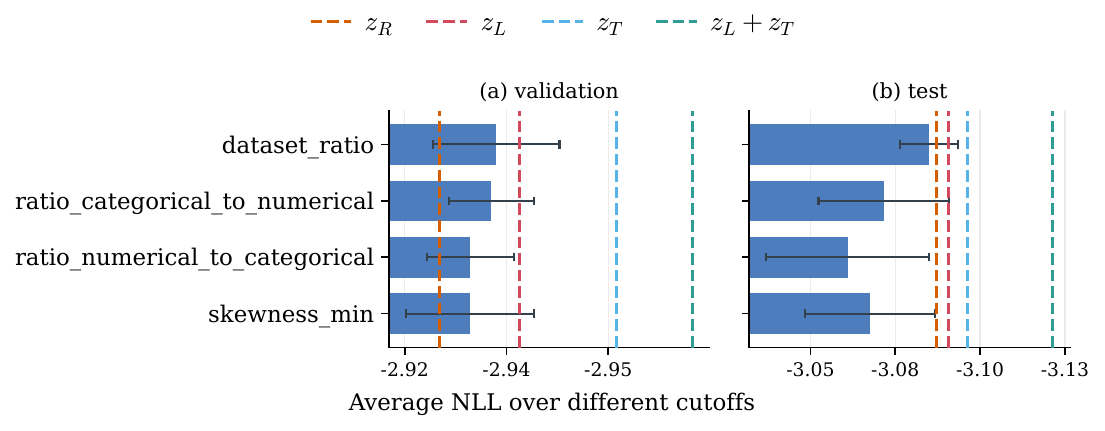}
    \caption{No dataset meta-feature beats the register token, while $z_L$ and $z_T$ do. NLL averaged over cutoffs (lower is better, to the right) on (a) the validation and (b) the test datasets, for the four of the 41 single meta-feature models whose validation NLL beats Real-LC-PFN. Dashed lines mark Real-LC-PFN ($z_R$), the single-token models $z_L$ and $z_T$, and CTX-LC-PFN ($z_L{+}z_T$). Error bars are the seed-paired standard error of the difference to Real-LC-PFN.}
    \label{fig:dmeta-val-test}
\end{figure}

\begin{figure}[t]
    \centering
    \includegraphics[width=0.78\linewidth]{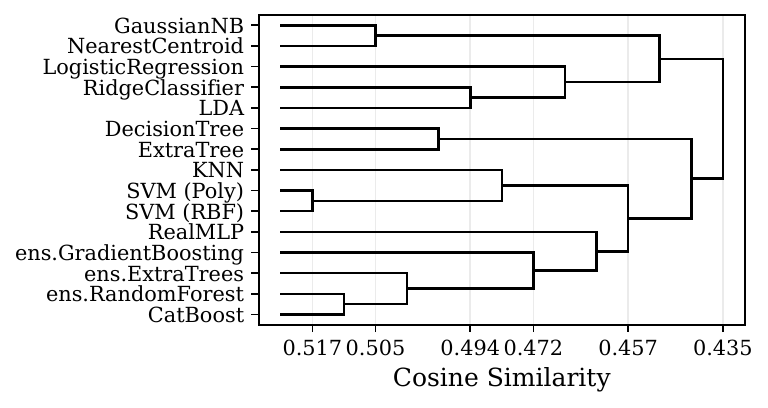}
    \caption{Learner identity tokens recover algorithm families. Average-linkage hierarchical clustering based on mean cosine similarity across random seeds.}
    \label{fig:learner-tree}
\end{figure}

\subsection{Which Context Helps?}
\label{sec:which-context}
We first ask whether dataset meta-features, summary statistics of a dataset, help extrapolate a learning curve. As in filter feature selection~\citep{guyon2003introduction}, we evaluate the 41 meta-features of auto-sklearn~\citep{feurer2015metafeature} one at a time: for each, we train a CTX-LC-PFN with that meta-feature as its only context token \(z_D\). Only four of them beat Real-LC-PFN on validation, and all of them fall behind it on test, whereas the learner token \(z_L\) and the training performance token \(z_T\) are both significantly better (Figure~\ref{fig:dmeta-val-test}). Some of these meta-features are nearly constant across datasets, so their token acts much like the register token of Real-LC-PFN. Dataset meta-features are thus non-trivial to make useful for extrapolation, and we do not include them in CTX-LC-PFN; the Appendix reports more results.

Since learner identity provides a strong conditioning signal, we next ask what the learner tokens $z_L$ capture.
Because the learner tokens are trained solely through the extrapolation objective, their proximity reflects behavioral similarity.
To expose this structure, we hierarchically cluster the tokens by cosine similarity averaged over different random seeds (Figure~\ref{fig:learner-tree}).
The resulting hierarchy mostly recovers algorithm families. The ensemble methods group together, the two single trees pair up, the SVMs join KNN, and ridge, LDA and logistic regression form a linear group.
These groups match the learner-dependent curve shapes reported in LCDB 1.1~\citep{yan2025lcdb}, which were obtained from the curves themselves, providing independent confirmation that the tokens encode curve behavior.
The Appendix shows the clustering for individual seeds.

\begin{table*}[t]
    \centering
    \small
    \setlength{\tabcolsep}{1.5pt}
    \begin{tabular}{l ccc ccc ccc}
        \toprule
        \multirow{2}{*}{LOC framework} & \multicolumn{3}{c}{Round $T{=}1$} & \multicolumn{3}{c}{Round $T{=}3$} & \multicolumn{3}{c}{Round $T{=}5$} \\
        \cmidrule(lr){2-4} \cmidrule(lr){5-7} \cmidrule(lr){8-10}
        & Failure$\,\downarrow$ & Cost Ratio$\,\downarrow$ & Total Cost$\,\downarrow$ & Failure$\,\downarrow$ & Cost Ratio$\,\downarrow$ & Total Cost$\,\downarrow$ & Failure$\,\downarrow$ & Cost Ratio$\,\downarrow$ & Total Cost$\,\downarrow$ \\
        \midrule
        Power law & $19{\pm}5\%$ & $11.43{\pm}1.47$ & $681{\pm}48$ & $12{\pm}4\%$ & $2.72{\pm}0.44$ & $436{\pm}46$ & $10{\pm}3\%$ & $1.47{\pm}0.25$ & $332{\pm}33$ \\
        mmf4 & $7{\pm}2\%$ & $13.00{\pm}1.20$ & $291{\pm}48$ & $6{\pm}2\%$ & $3.14{\pm}0.44$ & $219{\pm}36$ & $5{\pm}1\%$ & $1.78{\pm}0.24$ & $185{\pm}33$ \\
        LC-PFN & $4{\pm}1\%$ & $10.63{\pm}1.27$ & $164{\pm}36$ & $3{\pm}1\%$ & $2.13{\pm}0.29$ & $135{\pm}30$ & $3{\pm}1\%$ & $1.16{\pm}0.16$ & $129{\pm}23$ \\
        Real-LC-PFN (Ours) & $\mathbf{2{\pm}0\%}$ & $7.40{\pm}0.90$ & $\mathbf{81.8{\pm}28.5}$ & $\mathbf{0.1{\pm}0.0\%}$ & $1.22{\pm}0.15$ & $\mathbf{5.71{\pm}1.62}$ & $\mathbf{0.03{\pm}0.03\%}$ & $0.63{\pm}0.09$ & $\mathbf{1.76{\pm}0.62}$ \\
        CTX-LC-PFN (Ours) & $\mathbf{2{\pm}0\%}$ & $\mathbf{6.79{\pm}0.82}$ & $97.0{\pm}39.6$ & $0.3{\pm}0.1\%$ & $\mathbf{1.15{\pm}0.14}$ & $9.99{\pm}4.03$ & $0.2{\pm}0.1\%$ & $\mathbf{0.60{\pm}0.08}$ & $6.31{\pm}2.51$ \\
        \bottomrule
    \end{tabular}
    \caption{PFN-based LOC fails less often, over-collects less, and realizes a lower total cost. Failure is the fraction of instances that do not reach the target $V^\star$ within $T$ rounds. Cost ratio is the excess data collected relative to the oracle requirement $x^\star$, i.e., $(x_{\mathrm{final}}-x_{n_0})/(x^\star-x_{n_0})-1$, averaged over successful runs; zero is oracle-optimal. Total cost is the realized objective~\eqref{eq:loc-costtogo} relative to the oracle, failures included; one is oracle-optimal. Mean\,$\pm$\,standard error over five seeds at $P=10^7$. }
    \label{tab:failure-cost}
\end{table*}

\subsection{Extrapolation Benchmark}

In the benchmark of Figure~\ref{fig: benchmark metric summary}, CTX-LC-PFN improves predictive likelihood and uncertainty calibration
across observation regimes.
In NLL, it attains the best average rank and significantly outperforms every other model, both aggregated over all cutoffs (Figure~\ref{fig:nll-cd-aggregate}) and per cutoff (see Appendix).
Quantile loss follows a similar trend to NLL. In calibration error, only Real-LC-PFN and CTX-LC-PFN are comparable to Chronos-2, far below the remaining baselines, and their calibration stays nearly flat across observed portions while that of Chronos-2 degrades toward short prefixes.
For point prediction, CTX-LC-PFN attains the lowest MAE on average, with the largest margin at the shortest prefixes, where auxiliary context compensates for the limited observation; the gap closes as more of the curve is observed.
Additional point metrics (MASE;~\citealp{hyndman2006another}, MSE, RMSLE) align with MAE (see Appendix).

Real-LC-PFN is generally the second strongest model.
In the high-observation regime, Chronos-2 overtakes Real-LC-PFN in NLL at the longest prefix and is the best calibrated.
Despite $4.5\times$ more parameters, Chronos-2 underperforms all PFN variants trained on real curves across all metrics with short prefixes, precisely the regime where extrapolation is most valuable.
Similarly, \textit{last1} becomes competitive on MAE in the high-observation regime, consistent with prior work
\citep{mohr2022lcdb, kielhofer2024learning}.

Figure~\ref{fig:scaling-test} scales the model size while holding the training data size fixed. CTX-LC-PFN improves consistently with model size, while Real-LC-PFN plateaus at the largest size. The benefit of context is largest at the smallest model and persists at the largest. See Appendix for more details.

\section{Learn-Optimize-Collect (LOC)}
\label{sec:loc}

\subsection{Experimental Setup}
All compared methods run the collection loop of Algorithm~\ref{alg:pfn-loc}, minimizing the same objective~\eqref{eq:loc-costtogo} with the same solver, and differ only in the requirement surrogate: the bootstrapped power law \(y=ax^{b}+c\) of the original LOC, \textit{mmf4}, and the PFN surrogates. We include the original LC-PFN and our medium-backbone Real-LC-PFN and CTX-LC-PFN of Section~\ref{sec:lc-extrapolation}, which use the upper bound of Equation~\eqref{eq:pfn-cdf} as \(\hat F\) in the Learn step.
LOC runs on single-fold raw curves, i.e., one individual curve per held-out dataset--learner pair, not averaged over splits; the raw curve itself decides success, and the oracle requirement \(x^\star\) is its first anchor that reaches \(V^\star\). Each instance starts from the 10\% observed portion and must reach a target accuracy \(V^\star\) within \(T\in\{1,3,5\}\) rounds; per curve, we sweep \(V^\star\) from just above the best observed accuracy to the full-curve best, so every target is reachable by construction. We set \(c=1\) and sweep \(P\in\{10^6,10^7,10^8\}\). The Appendix details the surrogates, solvers, backbone choice, and the full sweep.

\subsection{Results}
Table~\ref{tab:failure-cost} aggregates all runs over the target sweep and the random seeds into failure rates, cost ratios, and total cost.
At $P=10^7$, Real-LC-PFN and CTX-LC-PFN fail less often and over-collect less than every baseline at every round budget, with near-zero failure rates. Between the two, CTX-LC-PFN has the lower cost ratio throughout, while Real-LC-PFN has the marginally lower failure rate from $T=3$ on and the lower total cost. These differences are minor, within one standard error in cost ratio and a fraction of a percentage point in failure rate, and not statistically significant in total cost. In addition, our PFN-based methods decide $17$--$90\times$ faster than the original LOC strategy (see Appendix).

\section{Discussion}
\label{sec:discussion}

Our curves come from learners with fixed hyperparameter configurations, so they do not trace the tuned frontier that scaling laws describe~\citep{kaplan2020scaling}. Our aim is not to recover scaling laws for tabular data but to model how individual learners behave as data grows; since each configuration counts as its own learner, extrapolating them would recover that frontier.

Our finding that dataset meta-features do not improve extrapolation is consistent with results in algorithm selection, where \citet{ruhkopf2023masif} report their usefulness as negligible at best for MASIF, which instead describes a dataset through the partial learning curves of other algorithms on it. A natural next step is therefore to condition on multiple observed curves \citep{ruhkopf2023masif,rakotoarison2024context,lee2025cost}, which we leave to future work.

Of the two context tokens of CTX-LC-PFN, training performance is readily available, but learner identity can be missing for learners unseen during training. We evaluate this case on held-out learners in LCDB 1.1, where CTX-LC-PFN remains competitive with Real-LC-PFN, suggesting that the training performance token still carries signal (see Appendix).

The LOC evaluation of \citet{mahmood2025optimizing} averages learning curves over data splits and assumes they are strictly monotone. Such curves are rare in tabular data, where learning curves can plateau or be non-monotone \citep{yan2025lcdb}. Table~\ref{tab:failure-cost} therefore uses raw curves; on monotone mean curves, as in their setting, our methods remain competitive (see Appendix).

Although the empirical-prior training strategy and conditioning mechanism are general, the model evaluated here is trained on tabular classification curves and uses a tabular learner vocabulary. Applying the approach to other domains would therefore require a representative domain-specific collection of learning curves and suitable contextual variables. Evaluating such transfer remains future work.

\section{Conclusion}
Our results show that learning curve extrapolation need not rely on hand-designed synthetic priors. By learning from real curves and conditioning on learner identity and training performance, CTX-LC-PFN improves extrapolation and supports more reliable, efficient data-collection decisions. While evaluated on tabular classification, the underlying approach is broadly applicable wherever suitable learning curve data and context are available.

\section*{Acknowledgments}
We are grateful to Arber Zela and Frank Hutter for helpful input on an earlier draft of this work. We also thank the anonymous reviewers for their constructive comments and suggestions.

\bibliography{aaai2027}

\end{document}